\documentclass[letterpaper, 10 pt, conference]{ieeeconf}  %

\usepackage{array}
\usepackage{graphicx}
\usepackage{float}
\usepackage{amsmath}
\usepackage{booktabs}
\usepackage{threeparttable} %
\usepackage{booktabs} %
\usepackage{multirow} %
\usepackage{hyperref}
\let\IEEElabelindentsave\labelindent
\let\labelindent\relax
\usepackage{enumitem}
\let\labelindent\IEEElabelindentsave
\usepackage{amssymb}
\usepackage{eso-pic}
\AddToShipoutPictureBG*{%
\AtPageUpperLeft{%
\put(\LenToUnit{0.5\paperwidth},\LenToUnit{-0.55in}){%
\makebox[0pt]{\parbox{0.86\paperwidth}{\centering\scriptsize
\copyright~2026 IEEE. Personal use of this material is permitted. Permission from IEEE must be obtained for all other uses, in any current or future media, including reprinting/republishing this material for advertising or promotional purposes, creating new collective works, for resale or redistribution to servers or lists, or reuse of any copyrighted component of this work in other works.\\
Accepted version of the paper published in 2026 IEEE/RSJ International Conference on Intelligent Robots and Systems (IROS). DOI: 10.1109/IROS61738.2026.11777583}}}}}
\IEEEoverridecommandlockouts                              %

\title{\LARGE \bf
DexFIT: Force Informed Transfer for Dexterous Manipulation using Kinematically Isomorphic Tactile Glove
}

\author{Jaesung Lee$^{1,2}$, Sungwoo Park$^{1,2}$ and Donghyun Hwang$^{2}$%
\thanks{This work was supported in part by the Industrial Strategic Technology Development Program (RS-2024-00442029) funded by the Ministry of Trade, Industry and Energy (MOTIE, Korea), in part by the KIST Institutional Program, and in part by the Institute Strategic Development (ISD) Program. \textit{(Corresponding author: Donghyun Hwang)}}%
\thanks{All authors are with the Center for Humanoid Research, KIST, Seoul 02792, South Korea. Jaesung Lee and Sungwoo Park are also with Korea University, Seoul 02841, South Korea. ({\tt\footnotesize \{jay.lee; sungwoo.park; donghyun\}@kist.re.kr}).}}

\begin{document}

\maketitle
\thispagestyle{empty}
\pagestyle{empty}

\begin{abstract}
Acquiring high-quality demonstration data for dexterous robotic hand manipulation remains challenging because conventional methods either lose critical force information during collection or require complex, error-prone retargeting processes. In this paper, we propose DexFIT (Dexterous Force-Informed Transfer), a system designed to transfer human contact forces to a robotic hand in real-time through a kinematically isomorphic wearable glove equipped with integrated fingertip tactile sensors. The glove's 16-degree-of-freedom (DoF) joint structure is mechanically identical to the target robot hand, thereby eliminating the need for retargeting entirely. During data collection, a Force Generation (FG) module converts tactile readings from the operator's fingertips into supplementary joint angle commands, enabling the robot hand to generate contact forces proportional to the human's applied pressure. For autonomous deployment, an Adaptive Force Control (AFC) module monitors task progress and dynamically adjusts the grasp force of contacting fingers, detected via the robot's onboard tactile sensors. We trained a vision-free Diffusion Policy on the collected proprioceptive data---including joint positions, kinesthetic sensors, and tactile signals---and evaluated the system on a light bulb-screwing task. Experimental results show that DexFIT achieves a 100\% task completion rate in its optimal configuration, with a 36.8\% reduction in task completion time and 16.7\% reduction in energy consumption compared to position-only isomorphic control with AFC. In contrast, teleoperation without physical contact and position-only isomorphic control without AFC both failed to complete the task reliably. Our project page is at \url{https://jaylee00.github.io/Dex-FIT/}
\end{abstract}

\section{INTRODUCTION}

Deploying humanoid robots in unstructured environments requires dexterous multi-finger hands capable of manipulating tools designed for human use \cite{ref1}. Unlike parallel-jaw grippers, a multi-finger hand can change the 6-DoF pose of a grasped object within the hand workspace—the defining characteristic of dexterous manipulation \cite{ref1}. Many everyday tasks, such as turning a screwdriver, rotating a bulb, or using chopsticks, demand coordinated finger contact with controlled force \cite{ref2}. Position-only control is insufficient for such contact-rich operations because it cannot guarantee stable grasp force during object reorientation.

\begin{figure}[t] %
    \centering
    \includegraphics[width=\columnwidth]{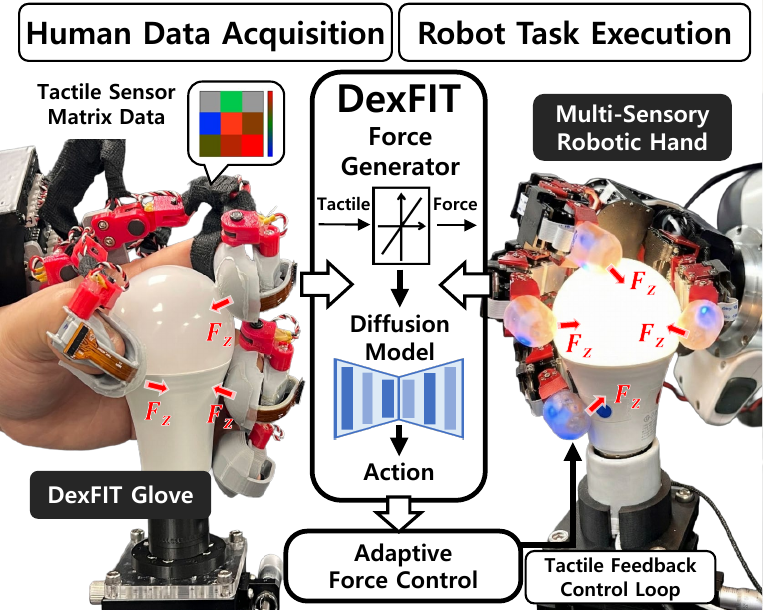}
    \caption{The DexFIT system enables real-time contact force transfer via a kinematically isomorphic glove during data collection and achieves stable autonomous manipulation by integrating a Diffusion Policy with adaptive force control.}
    \label{fig:dexfit}
\end{figure}

Two paradigms dominate dexterous hand control. Reinforcement learning (RL) has produced results such as Rubik’s cube solving with a Shadow Hand \cite{ref5}, but the sim-to-real gap for contact dynamics remains large \cite{ref6}. Imitation learning (IL) bypasses this gap by learning directly from human demonstrations, but its performance depends critically on data quality \cite{ref3}, \cite{ref4}.

Current demonstration collection methods for multi-finger hands each have limitations. Vision-based systems \cite{ref7}, \cite{ref8} suffer from occlusion at contact points—the regime where force information is most needed. VR teleoperation \cite{ref11} lacks haptic feedback and provides limited finger-level resolution. Bimanual VR setups \cite{ref10} focus on higher-level coordination rather than fingertip precision. Conventional data gloves such as the Manus glove and DOGlove \cite{ref9} measure the operator’s hand pose but require kinematic retargeting to the target robot, which introduces mapping errors \cite{ref17}.

Recent kinematically isomorphic systems address the retargeting problem by matching the glove’s joint topology to the robot hand’s. DEXOP \cite{ref14} uses a passive exoskeleton physically coupled to a robot hand, achieving 2.4$\times$ higher throughput than standard teleoperation. DexUMI \cite{ref13} uses the human hand directly as a manipulation interface with camera-based inpainting. KineDex \cite{ref15} employs kinesthetic teaching with an isomorphic device and records tactile data during demonstration. Exo-ViHa \cite{ref23} and ExoStart \cite{ref24} follow similar paradigms. These systems share the advantage of constraining the human hand to the robot hand’s kinematic degrees of freedom, enabling direct joint-to-joint transfer without retargeting and preserving the operator’s sense of contact.

However, none of these systems generates explicit, controllable contact forces during data collection. In DEXOP, forces arise implicitly from mechanical coupling and are uncontrolled. In DexUMI, no tactile sensing is present. KineDex records tactile data but applies force control only at deployment, not during collection. The demonstration data from these systems therefore encodes position trajectories but lacks explicit force information.

\begin{figure}[t] %
    \centering
    \includegraphics[width=\columnwidth]{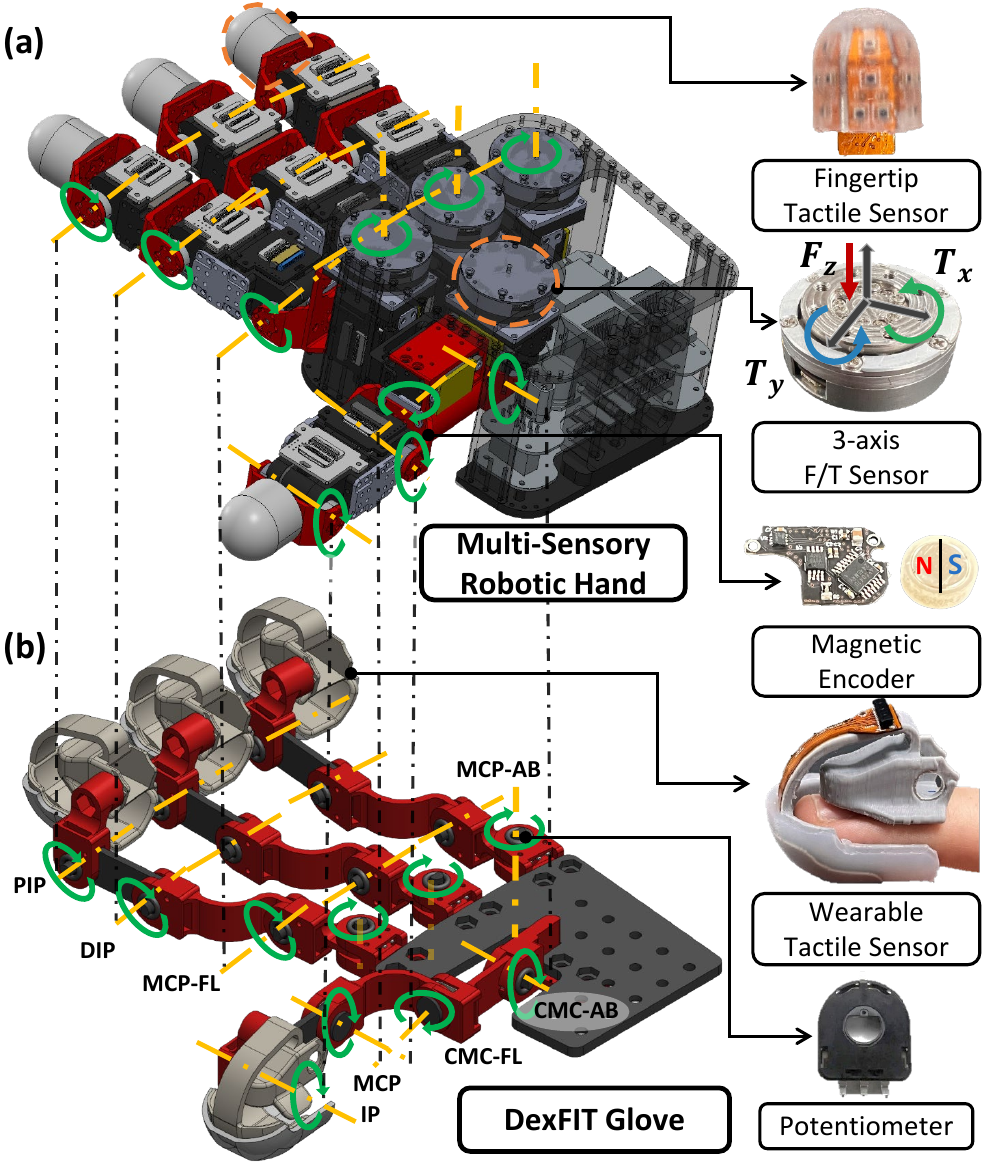}
    \caption{\textbf{DexFIT hardware.} \textbf{(a) Multi-Sensory Robotic Hand:} 16-DoF, 16 magnetic encoders, 4 tactile sensors (15 taxels each), and 4 kinesthetic sensors (3-axis). \textbf{(b) DexFIT glove:} 16-DoF (kinematically isomorphic), 16 rotary potentiometers, and 3 wearable tactile sensors (7 taxels each).}
    \label{fig:hardware}
\end{figure}

We present \textbf{DexFIT} (Dexterous Force-Informed Transfer), a wearable data glove that is kinematically isomorphic to a 16-DoF robot hand and integrates 21 barometric tactile sensors across three fingertips (Fig.~\ref{fig:dexfit}). DexFIT introduces two complementary force mechanisms:
\begin{itemize}
    \item \textbf{Force Generation (FG)} during data collection: Each fingertip module contains 7 barometric pressure sensors (BMP384, Bosch Sensortec) \cite{ref28}. When the operator contacts an object, the maximum tactile reading is multiplied by a calibrated gain $K$ and added to the joint angle command. This causes the robot hand’s fingers to curl further than the glove dictates, producing measurable contact forces proportional to the operator’s applied pressure.
    \item \textbf{Adaptive Force Control (AFC)} during deployment: At inference time, the robot hand’s onboard tactile sensors \cite{ref28} detect object contact. A velocity-based controller monitors bulb rotation velocity; when rotation stalls, the DIP joints of contacting fingers receive additional flexion commands, increasing grasp force until rotation resumes.
\end{itemize}

We train a vision-free Diffusion Policy \cite{ref3} on proprioceptive data collected via DexFIT—including joint positions, kinesthetic sensor readings, and binary tactile contact signals. On a light bulb-screwing task, the combination of FG and AFC achieves 100\% task completion with an average completion time of 26.45 s and average angular velocity of 9.107 deg/s. Compared to position-only isomorphic control with AFC, the task completion time decreases by 36.8\% and energy consumption decreases by 16.7\%. Teleoperation without physical contact fails entirely (0/5), and position-only isomorphic control without AFC achieves only 20\% success.

\begin{figure}[t] %
    \centering
    \includegraphics[width=\columnwidth]{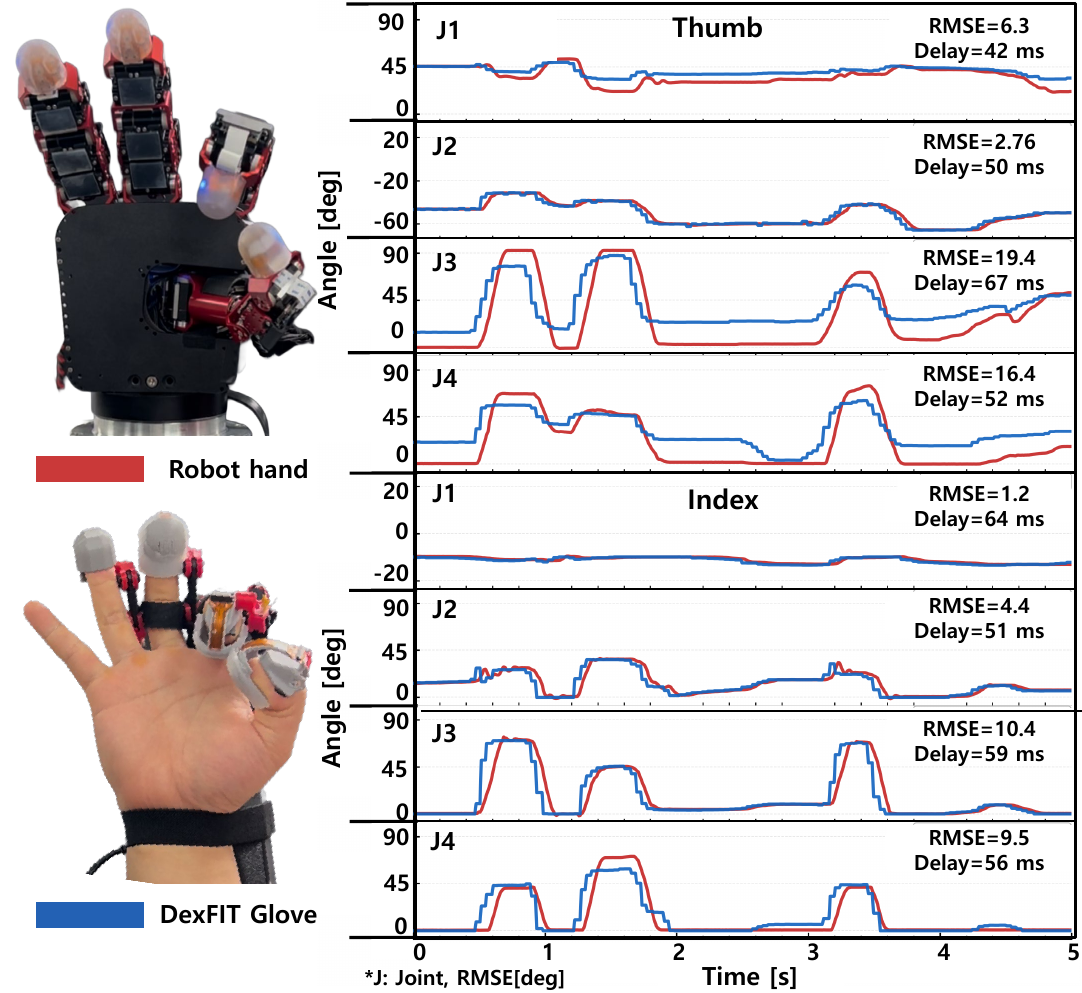}
    \caption{\textbf{Joint tracking comparison} during synchronized tap motions for thumb (top) and index (bottom) fingers. RMSE [deg] and time delay [ms] are annotated per joint.}
    \label{fig:tracking}
\end{figure}

\section{RELATED WORK}

\subsection{Data Collection for Dexterous Manipulation}
Vision-based methods reconstruct hand pose from cameras. DexPilot \cite{ref7} uses stereo tracking to control a 24-DoF Shadow Hand; DexMV \cite{ref8} extracts 3D hand pose from monocular video for training manipulation policies. Both suffer from occlusion during grasping, which is the regime where contact force information is most needed. VR-based systems such as Bunny-VisionPro \cite{ref11} and BiDex \cite{ref10} enable whole-arm teleoperation but provide no haptic feedback, and the kinematic mismatch between VR controllers and multi-finger hands requires retargeting.

Glove-based systems measure the operator’s hand pose more directly. The Manus glove and DOGlove \cite{ref9} provide vibrotactile feedback but still require retargeting to the target robot. Kinematically isomorphic designs eliminate retargeting entirely: DEXOP \cite{ref14} attaches a passive exoskeleton to the robot hand, and DexUMI \cite{ref13} uses the human hand as the manipulation interface with camera-based inpainting. In DEXOP, the operator and robot hand are physically linked, so the operator feels contact forces through the linkage; however, the force transmitted to the robot is implicit and not independently controllable. KineDex \cite{ref15} uses an isomorphic device for kinesthetic teaching and records tactile data, but force control is applied only at deployment via a learned policy, not during data collection. Exo-ViHa \cite{ref23} and ExoStart \cite{ref24} follow similar exoskeleton paradigms. Our system shares the isomorphic design principle but adds fingertip tactile sensors that actively drive the robot’s joint commands, generating explicit contact forces during data collection.

\subsection{Force Generation for Tool Manipulation}
Force control is relevant for contact-rich manipulation. ForceMimic \cite{ref12} uses a force/torque sensor to capture human wrench profiles for gripper tasks, achieving 54.5\% improvement over position-only policies. However, ForceMimic targets parallel-jaw grippers, not multi-finger hands. KineDex \cite{ref15} records tactile data from an isomorphic teaching device and applies learned force control at deployment, but the data collection stage uses only passive joint recording—no force is actively generated during demonstration. DEXOP \cite{ref14} transfers force through mechanical coupling, but this is implicit and uncontrolled. F-TAC Hand \cite{ref18} demonstrates the value of high-resolution tactile sensing for adaptive grasping but focuses on sensor hardware rather than demonstration collection.

DexFIT addresses a specific gap: generating explicit, quantitative contact forces during demonstration collection for multi-finger robot hands via wearable tactile sensors, and applying adaptive force control during autonomous deployment using the robot’s onboard tactile sensing.

\subsection{Policy Learning for Dexterous Manipulation}
Imitation learning for dexterous hands primarily uses Behavior Cloning (BC) \cite{ref22} and Diffusion Policy (DP) \cite{ref3}. DP models the action distribution as a denoising diffusion process, achieving state-of-the-art results on contact-rich tasks by capturing multimodal action distributions. ACT \cite{ref4} uses action chunking with transformers, and 3D Diffusion Policy \cite{ref21} extends diffusion to 3D observation spaces. Most IL work focuses on position-based or visual observations. HATO \cite{ref19} and ViTacFormer \cite{ref20} incorporate tactile signals into policy learning, but their tactile data comes from the robot’s sensors during execution, not from explicit force generation during human demonstration. Our approach is complementary: we improve the quality of demonstration data by embedding force information during collection, then train a standard DP on the enriched data.

\begin{figure}[t] %
    \centering
    \includegraphics[width=\columnwidth]{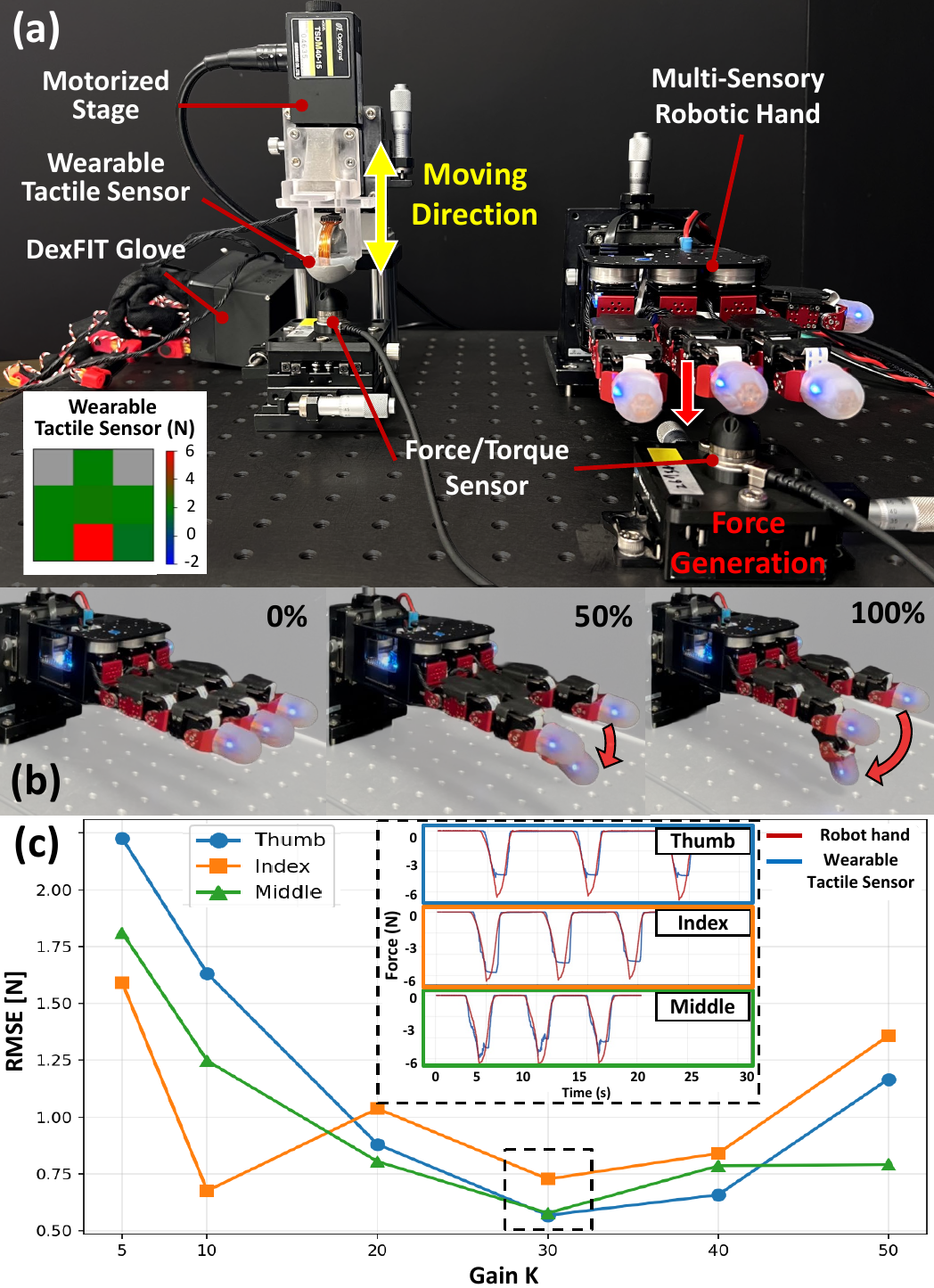}
    \caption{Force reproduction experiment for calibrating the gain $K$ that reproduces human contact force. \textbf{(a)} Experimental setup with dual F/T sensors. \textbf{(b)} Robot-hand force generation at 0\%, 50\%, and 100\% tactile input. \textbf{(c)} RMSE versus gain $K$; insets show raw force-time profiles at $K = 30$ for the three fingers.}
    \label{fig:calibration}
\end{figure}

\section{SYSTEM DESIGN}

\begin{figure*}[t] %
    \centering
    \includegraphics[width=0.95\textwidth]{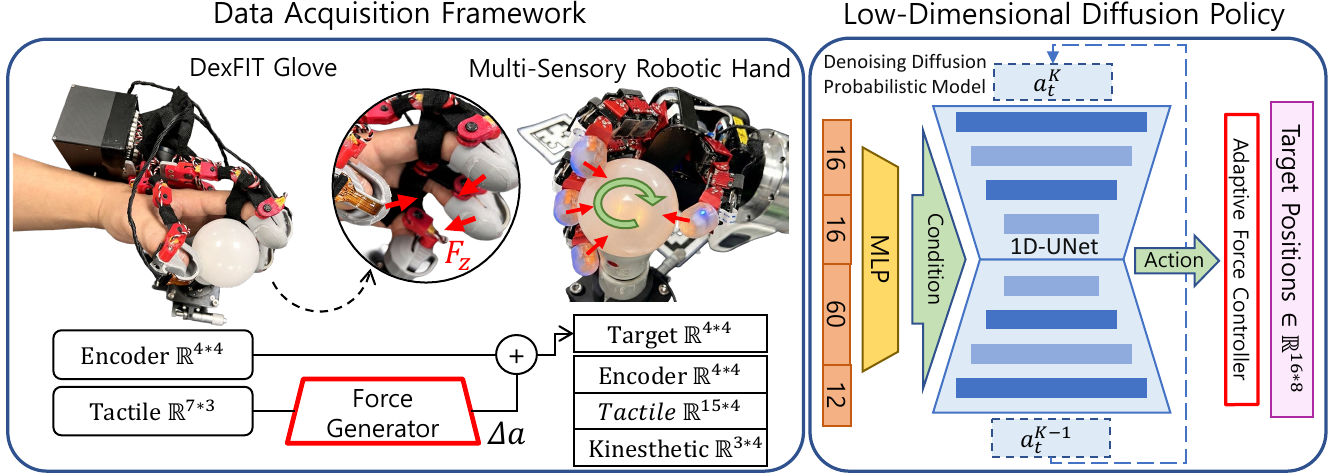}
    \caption{DexFIT framework. Left: data acquisition pipeline with Force Generator producing supplementary angle commands. Right: Diffusion Policy with Adaptive Force Controller.}
    \label{fig:framework}
\end{figure*}

The DexFIT system consists of a 16-DoF wearable glove and a 16-DoF robot hand connected by a real-time control pipeline via ROS 2 (Fig.~\ref{fig:framework}). The glove measures the operator’s joint angles and fingertip contact forces; the robot hand receives position commands augmented with tactile-driven force terms.

\subsection{Robot Hand Platform}
The target robot hand \cite{ref16} is a 16-DoF hand with four fingers (thumb, index, middle, ring), each having 4 DoF (Fig.~\ref{fig:hardware}(a)). Each finger is driven by modular actuators with integrated magnetic position sensors and current-based torque estimation.
The hand incorporates 60 barometric fingertip tactile sensors \cite{ref28} (15 per finger, 1.5~N capacity, 1.5~mN sensitivity, 250~Hz) and 4 three-axis kinesthetic force/torque sensors \cite{ref29} (one per finger, $F_z$ range $\pm 200$~N, $T_x, T_y$ range $\pm 1$~N$\cdot$m, 300~Hz). Unlike the motor's current-based torque estimation, these sensors directly measure the 3-axis force/torque transmitted at the finger base. Communication uses EtherCAT at up to 1~kHz. Throughout all experiments, the robot arm is locked in a fixed pose to isolate hand dexterity.

\subsection{DexFIT Glove}
The wearable glove replicates the kinematic structure of the robot hand (Fig.~\ref{fig:hardware}(b)). Each of the four fingers has 4 revolute joints. For the index, middle, and ring fingers, three parallel axes (PIP, DIP, and MCP-FL) provide flexion/extension, and one perpendicular axis (MCP-AB) provides adduction/abduction. The thumb consists of IP and MCP joints together with a 2-DoF carpometacarpal (CMC) saddle joint, realized by CMC-FL and CMC-AB axes. Mechanical hard stops limit each joint to [$-5^\circ$, $+95^\circ$], matching the robot's actuator range. Links are 3D-printed in PLA with Onyx nylon composite for load-bearing segments. The glove weighs approximately 180~g.

Joint angles are measured by 16 rotary potentiometers (RDC506018A, Alps Alpine), digitized by two external MCP3208 12-bit ADCs (Microchip) over SPI. This provides 4,096 counts per channel ($\sim$0.08$^\circ$ resolution), a 4$\times$ improvement over the MCU’s built-in 10-bit ADC. A linear calibration maps counts to degrees with $R^2 = 0.998$ and RMSE = 2.59$^\circ$ over a 190$^\circ$ range. The central MCU is an ATmega2560, connected to sensors via a custom 2-layer PCB.

As illustrated in Fig.~\ref{fig:tracking}, the joint tracking performance was evaluated during three repetitions of synchronized tap motions for the thumb and index fingers. Each joint is labeled $J1$ through $J4$, starting from the joint closest to the palm. The RMSE and time delay are annotated per joint. The thumb’s $J3$ and $J4$ joints exhibit higher RMSE values due to mechanical play in the CMC region, which accumulates with repeated use. The DexFIT force generation mechanism compensates for such positional errors by providing supplementary force commands during contact, ensuring task completion despite residual mechanical tolerance.

\subsection{Wearable Fingertip Tactile Sensors}
Three fingertip tactile modules (thumb, index, and middle) are integrated into the glove. Each module contains 7 barometric pressure sensors (BMP384, Bosch Sensortec) on a flexible PCB with 7~mm spacing. Each BMP384 is a piezoresistive absolute pressure sensor. 

The sensor surface is covered by a 3~mm layer of Ecoflex-50 (Smooth-On) silicone rubber, with a thin PLA plate on the outermost layer to improve contact force transmission. This layered structure---comprising the wearing surface, BMP384, Ecoflex-50, and PLA plate---was selected to minimize the dead zone observed with softer materials alone. External contact forces compress the elastomer, producing measurable pressure changes with a response time of $<$50~ms. All 21 taxels and 16 joint angles are read synchronously at approximately 100~Hz via SPI.

\subsection{Human-to-Robot Force Transfer}
The core mechanism of DexFIT converts the operator’s fingertip tactile readings into supplementary joint angle commands to generate contact force on the robot hand. For each finger $f \in \{\text{thumb, index, middle, ring}\}$, the target angle for joint $j$ is computed as:

\begin{equation}
    \theta_{j,cmd} = \theta_{j,glove} + K_j \cdot \frac{T_f}{T_{scale}}
\end{equation}

where $\theta_{j,glove}$ is the potentiometer-measured joint angle, $T_f = \max(\text{tactile readings for finger } f)$ is the maximum taxel value across the 7 sensors of the contacting fingertip, $T_{scale} = 1,000,000$ is a normalization constant, and $K_j$ is a per-joint gain. The ring finger, which has no dedicated tactile module, is synchronized with the middle finger’s tactile signal.

The gain $K$ was selected based on a force reproduction experiment using dual ATI Nano17 F/T sensors (see Fig.~\ref{fig:calibration}(a)). We swept $K \in \{5, 10, 30, 50\}$ for each finger and measured the Root Mean Square Error (RMSE) between human and robot force profiles. 

\begin{figure*}[t] %
    \centering
    \includegraphics[width=0.95\textwidth]{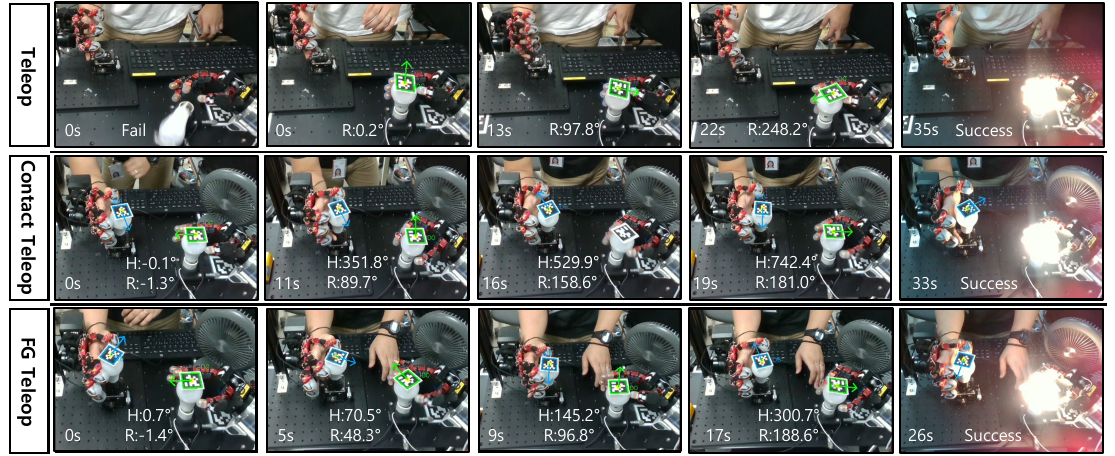}
    \caption{Data acquisition snapshots across three teleoperation modes. Timestamps, human (H) and robot (R) rotation angles shown per frame.}
    \label{fig:snapshots}
\end{figure*}
\begin{table*}[t]
\centering
\caption{Data Collection Performance Across Three Teleoperation Modes for Light Bulb-Screwing Task}
\label{tab:results}
\setlength{\tabcolsep}{14pt} %
\resizebox{\textwidth}{!}{%
\begin{tabular}{l cc ccccc}
\toprule
\multirow{2.5}{*}{\textbf{Teleoperation Mode}} & \multicolumn{2}{c}{\textbf{Features}} & \multirow{2.5}{*}{\textbf{Success/Try}} & \multirow{2.5}{*}{\begin{tabular}[c]{@{}c@{}}\textbf{Avg. Success} \\ \textbf{Time (s)}\end{tabular}} & \multirow{2.5}{*}{\begin{tabular}[c]{@{}c@{}}\textbf{Avg. Angular} \\ \textbf{Velocity (deg/s)}\end{tabular}} & \multirow{2.5}{*}{\begin{tabular}[c]{@{}c@{}}\textbf{Relative Execution} \\ \textbf{Rate (\%)}\end{tabular}} \\ \cmidrule(lr){2-3}
 & \textbf{Contact} & \textbf{FG} &  &  &  &  \\ \midrule
Teleoperation             & X & X & 10/21 & 33.35 $\pm$ 16.54 & 12.83 & -     \\
Contact Teleoperation     & O & X & 10/12 & 33.47 $\pm$ 5.81  & 10.43 & 40.69 \\
\textbf{FG Teleoperation} & \textbf{O} & \textbf{O} & \textbf{10/13} & \textbf{26.24 $\pm$ 5.85} & \textbf{15.07} & \textbf{48.53} \\ \bottomrule
\end{tabular}%
}
\end{table*}

The RMSE decreased with increasing $K$ up to $K = 30$, beyond which it increased again. At $K = 30$, the three-finger average RMSE was 0.63~N with Pearson correlation coefficients above 0.93 for all fingers. Consequently, we selected $K = 30$ for the DIP and PIP joints, and $K = 15$ for the MCP joints (half the distal gain to prevent excessive proximal flexion). The raw force-time data for $K = 30$ are illustrated in the insets of Fig.~\ref{fig:calibration}(c).

\section{METHOD}

\subsection{Problem Formulation}
We consider the task of in-hand light bulb screwing with the robot arm fixed. The goal is to rotate a light bulb inserted in a socket until the bulb lights up. The bulb begins to light at approximately 300$^\circ$ of cumulative rotation. The socket’s mechanical tolerance decreases progressively: the bulb inserts freely at first, but beyond approximately 300$^\circ$, the tolerance tightens, increasing friction. At approximately 450$^\circ$, the bulb is fully locked. This implies that the force required to continue rotating increases as the task progresses.

The state space consists of the robot hand’s 16 joint positions, 12 kinesthetic sensor readings (4 three-axis force/torque sensors, one at the base of each finger), and a binary tactile contact vector (1 per finger, indicating whether any taxel exceeds a threshold). The action space is 16-dimensional joint position targets. No vision is used. We define task success as reaching 300$^\circ$ of cumulative bulb rotation within 60 seconds, measured by tracking an ArUco marker attached to the bulb with an external RGB camera. A trial is considered failed if the bulb is dropped or if the rotation stalls for more than 10 seconds.

\subsection{Force Generation During Data Collection (FG)}
During demonstration, the operator wears the DexFIT glove and directly manipulates the light bulb in the robot hand’s grasp. The glove's 16 joint angles are streamed to the robot in real time. Simultaneously, the tactile-to-$\Delta\theta$ mapping adds supplementary flexion to the robot’s DIP, PIP, and MCP joints whenever the operator’s fingertips contact the bulb. The maximum value among the 7 taxels of each contacting fingertip is used as $T_f$. The resulting force helps the robot maintain a stable grasp during rotation. All sensor channels are recorded in HDF5 files at 100~Hz: joint positions $\in \mathbb{R}^{16}$, target angles $\in \mathbb{R}^{16}$, kinesthetic readings $\in \mathbb{R}^{12}$, and tactile readings $\in \mathbb{R}^{60}$.

\subsection{Adaptive Force Control During Deployment (AFC)}
At inference time, the learned policy outputs joint position targets. AFC augments these targets in proportion to the deficit in task execution speed, applying additional flexion only to fingers whose tactile sensors detect contact. Let $\omega$ denote the bulb rotation velocity (deg/s), computed from the ArUco marker tracking. We define a velocity error:
\begin{equation}
    e_\omega = \text{clip}(10 - \omega, -10, 10)
\end{equation}
and a force gain:
\begin{equation}
    g_{AFC} = \max(0, \frac{e_\omega}{10} \cdot G_{max})
\end{equation}
where $G_{max} = 500$ is the maximum force gain in encoder counts. For each finger $f$, the per-finger tactile activation is:
\begin{equation}
    \tau_f = 
    \begin{cases} 
    1 & \text{if } \max(\text{tactile}_f) > \tau_{thresh} \\
    0 & \text{otherwise}
    \end{cases}
\end{equation}

When the bulb rotation velocity drops below the target (10 deg/s), $g_{AFC}$ increases, commanding the contacting fingers’ DIP joints to curl further. This mechanism addresses the increasing friction as the tolerance tightens beyond 300$^\circ$.

\subsection{Vision-Free Diffusion Policy}
We train a Denoising Diffusion Probabilistic Model (DDPM) \cite{ref26} in the Diffusion Policy framework \cite{ref3}. The architecture consists of two modules:

\begin{itemize}
    \item \textbf{Observation Encoder:} A 2-layer MLP maps the observation sequence $o_{1:T_{obs}}$, where each $o \in \mathbb{R}^{32}$ (16 joint positions + 12 kinesthetic + 4 binary tactile), to a global conditioning vector $c \in \mathbb{R}^{256}$. We use layer normalization and Mish activations.
    \item \textbf{1D U-Net Denoiser:} A conditional 1D U-Net with channel dimensions (64, 127, 256), kernel size 3, and FiLM conditioning \cite{ref3} takes noisy action sequences $a^k_t \in \mathbb{R}^{16 \times 16}$ and diffusion timestep $k$, conditioned on $c$, and predicts the noise $\epsilon$. 
\end{itemize}

\begin{figure}[t] %
    \centering
    \includegraphics[width=\columnwidth]{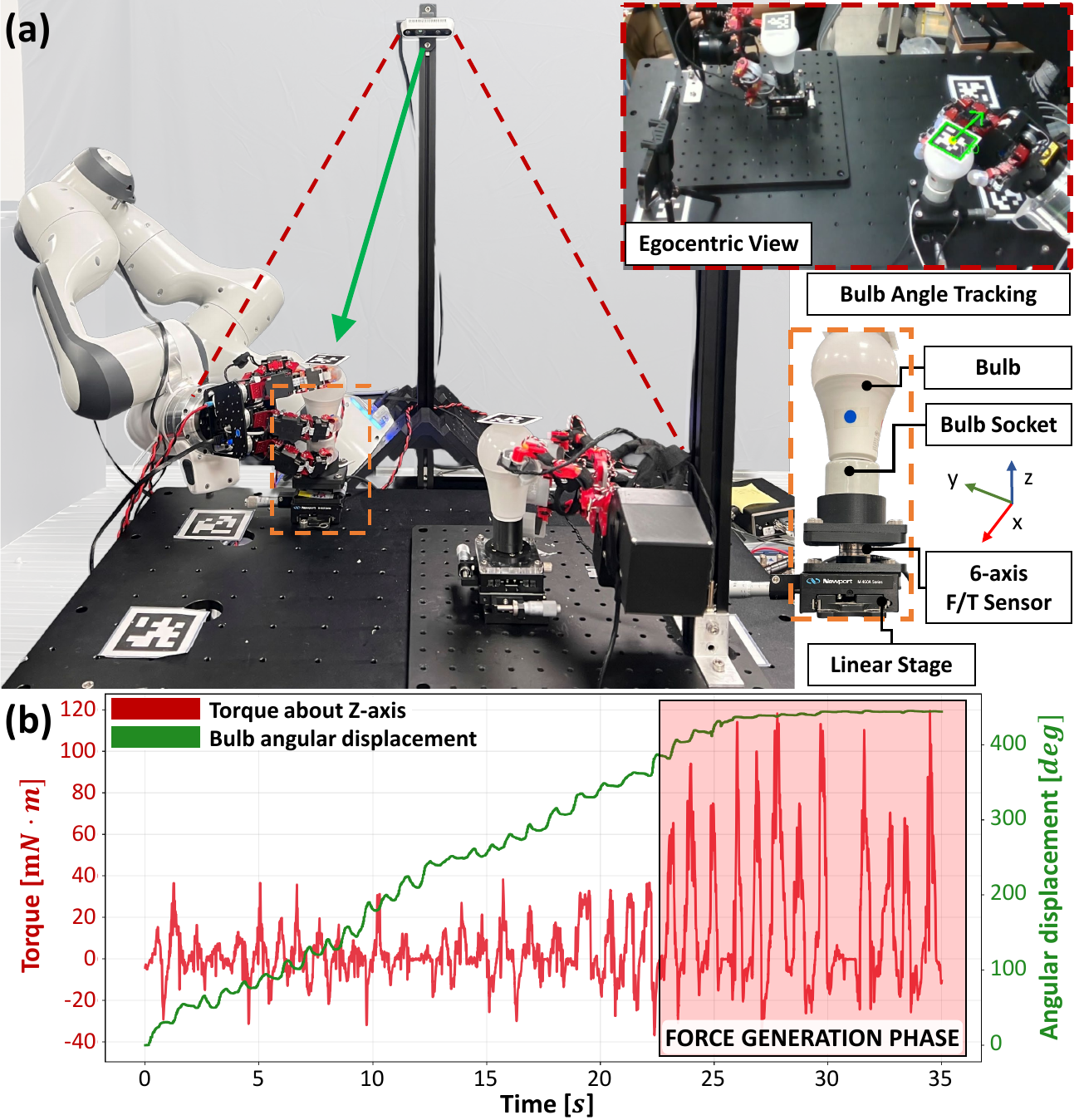}
    \caption{\textbf{(a)} Experimental setup for data acquisition and deployment. An RGB camera tracks the bulb rotation angle, and a 6-axis F/T sensor logs the forces applied to the bulb. \textbf{(b)} Z-axis torque ($T_z$) and cumulative bulb rotation angle during a DexFIT deployment trial; the shaded region indicates the Force Generation Phase.}
    \label{fig:experiment}
\end{figure}

\textbf{Training \& Inference:} We use a cosine noise schedule \cite{ref27} with $T = 100$ diffusion steps. At inference, we use DDIM \cite{ref25} with 10 deterministic steps for fast sampling. Action chunking uses $T_{obs} = 2$, $T_{pred} = 16$, and $T_{exec} = 8$. Training uses the Adam optimizer ($lr = 10^{-4}$) with cosine annealing over 600 epochs.

 \section{EXPERIMENTS AND RESULTS}

\subsection{Data Collection Protocol}
We compare three data collection conditions for the light bulb-screwing task to evaluate the impact of force-informed demonstrations:

\begin{itemize}
    \item \textbf{Teleoperation:} The operator's hand is constrained to the robot hand's kinematic DoF, and joint angles are transferred 1:1, but the operator gestures in free space without physical contact with the bulb. This condition tests whether trajectory-only data can produce a functional policy.
    \item \textbf{Contact Teleoperation (FG off):} Same as Teleoperation, but the operator physically manipulates the bulb through the isomorphic link. Only position information is recorded.
    \item \textbf{Force Generation Teleoperation (FG on):} Same as Contact Teleoperation, but with the tactile-to-$\Delta\theta$ mapping (Eq. 1) enabled. The robot hand generates contact forces proportional to the operator's fingertip pressure during manipulation.
\end{itemize}

For each condition, we collected 10 successful demonstrations (Fig.~\ref{fig:snapshots}). Table~\ref{tab:results} summarizes the data collection performance. To obtain 10 successful demonstrations, the operator required 21 attempts in the Teleoperation condition, 12 in Contact Teleoperation, and 13 in Force Generation Teleoperation. 

The Force Generation (FG on) condition achieved the shortest average success time, a 21.6\% reduction compared to Contact Teleoperation, and the highest average angular velocity. The \textit{Relative Execution Rate}, which measures how closely the robot's bulb rotation tracks the human's intended rotation, was also highest for Force Generation (48.53\% vs. 40.69\% for Contact Teleoperation), indicating that the force-informed data more faithfully transfers the operator's manipulation intent.

\begin{table*}[t]
\centering
\caption{Ablation Study on the Components of DexFIT for Light Bulb-Screwing Task}
\label{tab:ablation}
\setlength{\tabcolsep}{3.5pt} 
\renewcommand{\arraystretch}{1.2}
\small 
\begin{tabular*}{\textwidth}{@{\extracolsep{\fill}} l ccc ccccc cc @{}}
\toprule
\multirow{3}{*}{\textbf{Method}} & \multicolumn{3}{c}{\textbf{Features}} & \multirow{3}{*}{\begin{tabular}[c]{@{}c@{}}\textbf{Success} \\ \textbf{Rate (\%)}\end{tabular}} & \multirow{3}{*}{\begin{tabular}[c]{@{}c@{}}\textbf{Task} \\ \textbf{Time (s)}\end{tabular}} & \multirow{3}{*}{\begin{tabular}[c]{@{}c@{}}\textbf{Avg. Angle} \\ \textbf{Vel. (deg/s)}\end{tabular}} & \multirow{3}{*}{\begin{tabular}[c]{@{}c@{}}\textbf{Max. Rot.} \\ \textbf{Angle (deg)}\end{tabular}} & \multirow{3}{*}{\begin{tabular}[c]{@{}c@{}}\textbf{Energy} \\ \textbf{Cons. (kJ)}\end{tabular}} & \multirow{3}{*}{\begin{tabular}[c]{@{}c@{}}\textbf{No. of} \\ \textbf{Trials}\end{tabular}} & \multirow{3}{*}{\begin{tabular}[c]{@{}c@{}}\textbf{No. of} \\ \textbf{Demos}\end{tabular}} \\ \cmidrule(lr){2-4}
 & \textbf{Con-} & \multirow{2}{*}{\textbf{FG}} & \multirow{2}{*}{\textbf{AFC}} & & & & & & & \\ 
 & \textbf{tact} & & & & & & & & & \\ \midrule
Teleop. (AFC off)         & X & X & X & 0   & -     & 1.186 & 318.73 & -     & 5 & 10 \\
Teleop. (AFC on)          & X & X & O & 0   & -     & 3.881 & 49.87  & -     & 5 & 10 \\
Contact Teleop. (AFC off) & O & X & X & 20  & 40.39 & 4.374 & 357.99 & 571.2 & 5 & 10 \\
Contact Teleop. (AFC on)  & O & X & O & \textbf{100} & 41.86 $\pm$ 9.31 & 6.603 & 430.52 & 576.3 & 5 & 10 \\
FG Teleop. (AFC off)      & O & O & X & \textbf{100} & 31.48 $\pm$ 5.37 & 7.366 & \textbf{447.35} & 543.9 & 5 & 10 \\ \midrule
\textbf{DexFIT (Ours)}   & \textbf{O} & \textbf{O} & \textbf{O} & \textbf{100} & \textbf{26.45 $\pm$ 1.41} & \textbf{9.107} & 435.82 & \textbf{479.9} & 5 & 10 \\ \bottomrule
\end{tabular*}
\end{table*}

\subsection{Policy Deployment Results}
We evaluate the learned Diffusion Policy under six conditions, varying the data source (Teleoperation, Contact Teleoperation, and Force Generation) and the status of Adaptive Force Control (AFC on/off). For each condition, 10 demonstrations were used for training, and 5 deployment trials were conducted for evaluation. 

Success is defined as reaching 300$^\circ$ of cumulative bulb rotation within 60~s (Fig.~\ref{fig:experiment}(a)). After passing the 300$^\circ$ threshold, the robot continues rotating until it stalls; however, this post-success portion is excluded from the performance analysis to ensure consistency. Energy consumption is computed as the supply voltage multiplied by the total motor current summed over all 16 joints and integrated over the trial duration.

Table~\ref{tab:ablation} summarizes the quantitative results across all evaluated modalities. The combination of Force Generation (FG) during data collection and Adaptive Force Control (AFC) during deployment achieved the highest reliability and efficiency.
\subsection{Performance Analysis}

\textbf{Teleoperation without physical contact fails entirely.} Policies trained on Teleoperation data achieve 0/5 success regardless of AFC. Because the operator gestured in free space during data collection, the learned trajectories do not encode the bulb’s shape or position. At deployment, the hand frequently knocks the bulb off the socket.

\textbf{Kinematically isomorphic position control alone is insufficient.} Contact Teleoperation with AFC off achieves only 20\% success (1/5). Although joint angles are transferred accurately through the isomorphic link, position-only control cannot guarantee adequate grasp force. The robot hand produces rubbing motions against the bulb surface without generating sufficient friction to rotate it.

\textbf{AFC with robot hand tactile feedback is necessary.} Enabling AFC on the Contact Teleoperation data increases the success rate from 20\% to 100\%. The average angular velocity increases from 4.374 to 6.603~deg/s (a 51\% increase). This demonstrates that the robot hand’s tactile sensors, combined with task-progress feedback (bulb rotation velocity), can compensate for the absence of force information in the demonstration data.

\textbf{Force Generation (FG) further improves performance.} Using FG-informed data even with AFC off achieves 100\% success, with a completion time of 31.48~s—considerably shorter than Contact Teleoperation with AFC on (41.86~s). This indicates that force-informed demonstration data produces a policy that inherently applies appropriate grasp forces, even without the active AFC module during deployment.

\textbf{DexFIT (FG + AFC) achieves the best overall performance.} The combination of force-informed data and AFC yields the shortest completion time (26.45~s), the highest angular velocity (9.107~deg/s), and the lowest energy consumption (479.9~kJ). Compared to Contact Teleoperation with AFC on, the completion time decreases by 36.8\% (41.86 $\rightarrow$ 26.45~s) and the energy consumption decreases by 16.7\% (576.3 $\rightarrow$ 479.9~kJ). The lower energy consumption indicates that the force-informed policy generates more efficient manipulation trajectories that do not require excessive actuator effort.

\subsection{Torque Analysis}

As illustrated in Fig.~\ref{fig:experiment}(b), the $Z$-axis torque ($T_z$) applied to the bulb during a DexFIT deployment trial exhibits a characteristic profile. As the bulb rotation approaches 300$^\circ$, the socket tolerance decreases and friction increases correspondingly.

The torque $T_z$ rises in this regime, confirming that the Adaptive Force Control (AFC) module effectively detects the decrease in rotation velocity and commands additional force to maintain rotation through the high-friction phase. This adaptive behavior ensures task completion where position-only control would otherwise stall.

\subsection{Effect of Demonstration Count}
In a preliminary scaling experiment, we evaluated the impact of demonstration quantity by training the Diffusion Policy on 40 Force Generation (FG) demonstrations instead of 10. The results indicate that additional demonstrations considerably improve policy efficiency:

\begin{itemize}
    \item \textbf{Completion Time:} Decreased to 24.22 $\pm$ 11.50~s.
    \item \textbf{Avg. Angular Velocity:} Increased to 11.342~deg/s.
    \item \textbf{Energy Consumption:} Decreased to 432.4~kJ.
\end{itemize}

The mean values represent the highest efficiency among all tested conditions in this study. While this suggests that policy performance scales positively with data volume, we do not present a systematic study of demonstration scaling here. The saturation point, where additional data yields diminishing returns, remains unknown and likely depends on specific task complexity.

\section{CONCLUSION}

This paper presents \textbf{DexFIT}, a system for force-aware dexterous manipulation data collection and deployment using a kinematically isomorphic wearable glove with integrated tactile sensors. We introduce two complementary force generation mechanisms: (1) \textbf{Force Generation (FG)} during data collection, where the operator’s fingertip pressure is converted to supplementary robot joint commands in real-time, and (2) \textbf{Adaptive Force Control (AFC)} during deployment, where the robot hand’s tactile sensors monitor contact and adjust grasp force based on task progress.

Our experiments on a light bulb-screwing task demonstrate several key insights:
\begin{enumerate}[label=(\alph*)]
    \item Teleoperation without physical contact produces unusable demonstrations for contact-rich tasks, as policies trained on such data fail universally.
    \item Kinematically isomorphic position-only control is necessary but not sufficient, as the robot cannot maintain reliable grasp force through position commands alone.
    \item Robot hand tactile sensing enables contact-aware AFC, which is critical for adapting force during autonomous deployment.
    \item Force-informed demonstrations (DexFIT) combined with AFC achieve a 100\% task completion rate, the only configuration to do so in our evaluations.
    \item While as few as 10 demonstrations suffice for robust performance, increasing to 40 demonstrations significantly improves energy efficiency and trajectory optimization.
\end{enumerate}

These results provide strong evidence that explicit force generation—at both the data collection stage and the deployment stage—is essential for contact-rich dexterous manipulation with multi-finger robot hands.

\section{LIMITATIONS AND FUTURE WORK}
\label{sec:limitations}

This work has several limitations that motivate future research. 
First, we demonstrate only a single task (light bulb screwing). 
Generalization to other contact-rich tasks such as valve turning, screwdriver operation, or pen manipulation remains to be shown. 
Second, the current system uses a fixed bulb size; varying object geometry would test the system’s adaptability. 
Third, the AFC gain $G_{max}$ is manually tuned; an adaptive mechanism that learns optimal gains from data could improve robustness. 
Fourth, the relationship between the number of demonstrations and policy quality deserves systematic study---our results suggest diminishing returns beyond 10 demos, but the optimal number likely depends on task complexity.

In future work, we plan to: 
(a) extend DexFIT to multiple tasks and object geometries, 
(b) integrate robot arm motion for full 6-DoF + hand manipulation, 
(c) investigate whether the force-informed data can improve vision-based policies (e.g., DP3, ACT), 
(d) add more tactile sensors to the palm and proximal phalanges for richer force feedback, and 
(e) explore the effect of demonstration quantity and quality on policy generalization.

\addtolength{\textheight}{-8cm}   %

\bibliographystyle{IEEEtran}
\bibliography{references}

\end{document}